\documentclass[letterpaper]{article} 
\usepackage[draft]{aaai2027}  
\usepackage[hyphens]{url}  
\usepackage{graphicx} 
\usepackage{natbib}  
\usepackage{caption} 
\usepackage{algorithm}
\usepackage[noend]{algpseudocode}
\usepackage{array}

\usepackage{newfloat}
\usepackage{listings}
\DeclareCaptionStyle{ruled}{labelfont=normalfont,labelsep=colon,strut=off} 
\floatstyle{ruled}
\newfloat{listing}{tb}{lst}{}
\floatname{listing}{Listing}

\usepackage{booktabs}

\usepackage{graphicx} 
\usepackage{amsmath}
\usepackage{amsthm}
\usepackage{amssymb}
\usepackage{amsfonts}
\usepackage{url}
\usepackage{tikz}
\usetikzlibrary{arrows.meta, positioning}
\usepackage{paralist}
\usepackage{xspace}
\usepackage{nicematrix} 
\usepackage{multirow}
\usepackage{tabularx}
\usepackage{makecell}
\usepackage{siunitx} 

\usepackage{thmtools} 
\usepackage{comment}
\usepackage{xcolor}
\definecolor{nicepurple}{RGB}{140, 60, 140}  

\usepackage{needspace}

\everymath{\it}\everydisplay{\it}

\newenvironment{mysplit}%
  {\begin{array}{l}}%
  {\end{array}}

  {\begin{equation}\begin{array}{l}}
  {\end{array}\end{equation}}

\declaretheoremstyle[
  spaceabove=3pt,
  spacebelow=3pt,
  headfont=\bfseries,
  bodyfont=\normalfont,
  headpunct={.},
  postheadspace=1em,
]{mystyle}

\declaretheoremstyle[
  spaceabove=3pt,
  spacebelow=3pt,
  headfont=\bfseries,
  bodyfont=\normalfont,
  headpunct={.},
  postheadspace=1em,
  qed=$\blacksquare$,
]{examplestyle}

\declaretheoremstyle[
  spaceabove=3pt,
  spacebelow=3pt,
  headfont=\bfseries,
  bodyfont=\normalfont,
  headpunct={.},
  postheadspace=1em,
  qed=$\lozenge$,
]{propstyle}

\declaretheoremstyle[
  spaceabove=3pt,
  spacebelow=3pt,
  headfont=\bfseries,
  bodyfont=\normalfont,
  headpunct={.},
  postheadspace=1em,
  qed=$\blacklozenge$,
]{defstyle}

\declaretheorem[style=defstyle,      name=Definition]{definition}

\declaretheorem[style=examplestyle, name=Example]{example}

\algnewcommand\algorithmicparfor{\textbf{in parallel for}}
\algdef{SE}[PARFOR]{ParFor}{EndParFor}[1]%
  {\algorithmicparfor\ #1\ \algorithmicdo}%
  {}
\algtext*{EndParFor}

\usepackage{tcolorbox}
\tcbuselibrary{breakable,skins}

\newtcolorbox{myblock}[1]{
  enhanced,
  breakable,
  colback=black!2,
  colframe=black!30,
  boxrule=0.4pt,
  sharp corners,
  boxsep=0pt,
  left=6pt,
  right=6pt,
  top=5pt,
  bottom=5pt,
  before skip=8pt,
  after skip=8pt,
  before upper={\noindent\textbf{#1.}\enspace}
}

\newcommand{\todo}[1]{\textbf{\color{blue}[TODO: #1]}}

\makeatletter
\newcommand\customsize{\@setfontsize\customsize\@viiipt\@ixpt} 
\makeatother
\makeatletter
\newcommand\smallersize{\@setfontsize\smallersize\@vipt\@viipt} 
\makeatother

\DeclareMathOperator{\val}{{=}}

\DeclareMathOperator{\plus}{{+}}  
\DeclareMathOperator{\minus}{{-}}  

\def\happensAt{\textsf{\customsize happensAt}}

\def\holdsAt{\textsf{\customsize holdsAt}}
\def\holdsshort{\textsf{\customsize h}}

\def\initiatedAt{\textsf{\customsize initiatedAt}}
\def\initshort{\textsf{\customsize i}}

\def\terminatedAt{\textsf{\customsize terminatedAt}}

\def\termshort{\textsf{\customsize t}}

\newcommand{\initiated}[3]{\textsf{\initiatedAt($\mathit{#1\val #2,\ #3}$)}}
\newcommand{\terminated}[3]{\textsf{\terminatedAt($\mathit{#1\val #2,\ #3}$)}}
\newcommand{\holds}[3]{\textsf{\holdsAt($\mathit{#1\val #2,\ #3}$)}}

\newcommand{\happens}[2]{\textsf{\happensAt($\mathit{#1,\ #2}$)}}

\def\nbf{\textsf{\customsize not}}

\def\true{\textsf{\customsize true}}
\def\false{\textsf{\customsize false}}

\def\bigo{\mathcal{O}}
\def\booleans{\mathbb{B}}
\def\booleanpairs{\booleans^2}

\def\initarray{\iota}
\def\termarray{\tau}
\def\nottermarray{\nu}
\def\initnottermarray{\initarray\nu}
\def\holdsarray{h}

\def\astar{a^*}
\def\bstar{b^*}

\newcommand{\bx}[1]{\fbox{\strut $#1$}}

\def\opbase{\otimes}
\def\ecop{{\opbase_{\booleanpairs}}}

\def\pecop{{\opbase_{\realpairsscript}}}

\def\naturals{\mathbb{N}}
\def\reals{\mathbb{R}}
\newcommand{\positivereals}{%
  \mathbb{R}_{\geq 0}%
}   
\newcommand{\positiverealsscript}{%
  \mathbb{R}_{\scalebox{0.6}{\(\scriptstyle \geq 0\)}}%
}   
\def\integers{\mathbb{Z}}
\def\realpairs{\positivereals^2}
\def\realpairsscript{\positiverealsscript^2}

\newcommand{\holdselem}[3]{\holdsarray[#1{,}#2{,}#3]}
\newcommand{\initelem}[3]{\initarray[#1{,}#2{,}#3]}

\newcommand{\nottermelem}[3]{\nottermarray[#1{,}#2{,}#3]}

\def\window{\Omega}

\def\transfun{\phi}
\def\boolrec{\transfun^{\booleans}}
\newcommand{\boolrect}[1]{\boolrec_{#1}}

\def\probrec{\transfun^{\positiverealsscript}}
\newcommand{\probrect}[1]{\probrec_{#1}}

\def\pholdsarray{\holdsarray}
\def\pinitarray{\initarray}

\def\pnottermarray{\nottermarray}
\def\pinitnottermarray{\initnottermarray}

\def\prob{P}

\newcommand{\pholdselem}[3]{\holdsarray[#1{,}#2{,}#3]}
\newcommand{\pinitelem}[3]{p_{\initarray}[#1{,}#2{,}#3]}

\newcommand{\pnottermelem}[3]{p_{\nottermarray}[#1{,}#2{,}#3]}
\newcommand{\pinitnottermelem}[3]{p_{\initnottermarray}[#1{,}#2{,}#3]}

\def\holdsevent{\holdsshort(U{,} T{\minus} 1)}
\def\initevent{\initshort(U{,} T{\minus} 1)}
\def\termevent{\termshort(U{,} T{\minus} 1)}

\def\seqec{Serial-Scan}
\def\parec{Parallel-Scan}

\title{Parallelised Inference in the Event Calculus}
\author{
    Periklis Mantenoglou\textsuperscript{\rm 1},
    Efthimis Tsilionis\textsuperscript{\rm 2},
    Alexander Artikis\textsuperscript{\rm 3,2},
    Pedro Zuidberg Dos Martires\textsuperscript{\rm 1}
}
\affiliations{
    \textsuperscript{\rm 1}Örebro University, Sweden\\
    \textsuperscript{\rm 2}NCSR ``Demokritos'', Greece\\
    \textsuperscript{\rm 3}University of Piraeus, Greece\\

    periklis.mantenoglou@oru.se, eftsilio@iit.demokritos.gr, a.artikis@unipi.gr, pedro.zuidberg-dos-martires@oru.se
}

\begin{document}

\maketitle

\begin{abstract}
The Event Calculus (EC) is a logical formalism for modelling time-evolving domains and reasoning about the values of time-varying properties (`fluents') based on symbolic input events.
A central component of EC is the law of inertia, which propagates fluent values through time and is traditionally evaluated sequentially, yielding linear complexity in the length of the timeline.
We reformulate inertia evaluation as an all-prefix-sums computation, which the parallel-scan algorithm solves in logarithmic time, significantly improving the efficiency of EC frameworks.
We show that this reformulation generalises to tensor-based and probabilistic EC variants, and prove that, in each case, the results of parallel-scan coincide with those of the original inertia axiom.
A reproducible empirical evaluation demonstrates that our approach yields orders-of-magnitude speedups over sequential reasoning.
\end{abstract}


\section{Introduction}
The Event Calculus (EC) is a logical formalism for representing events and reasoning about their effects over time~\cite{kowalski86}.
EC has long served as a foundation for AI systems that reason about action and change, supporting narrative assimilation, abduction, commonsense reasoning, and planning~\cite{shanahan2000,mueller_2015}.
In recent years, EC has been used extensively for narrative assimilation over streaming data, a task often referred to as composite event recognition (CER)~\cite{DBLP:journals/vldb/GiatrakosAADG20}.
Several EC-based stream reasoners have been proposed for CER, including the Run-Time Event Calculus~\cite{DBLP:journals/tkde/ArtikisSP15,rtecarrow} and the Reactive Event Calculus~\cite{DBLP:journals/aamas/ChesaniMMT13,DBLP:journals/artmed/FalcionelliSTMC19}, as well as frameworks handling noisy streams~\cite{,DBLP:journals/ijar/MantenoglouAP23} and out-of-order streams~\cite{DBLP:journals/jair/TsilionisAP22}.

For CER, EC frameworks model composite events using EC `fluents', i.e., time-varying properties, and compute their values at each time-point. 
This is typically achieved in two steps: 
First, the EC system computes the time-points where the value of the fluent changes based on the input events, i.e., its so-called `initiations' and `terminations'.
Second, it applies the `law of inertia', which expresses that fluent values persist through time unless changed explicitly by events.
\begin{example}[Event Calculus Inertia]\label{ex:inertia}
Consider the CER task of recognising when two people, $P_1$ and $P_2$, are moving together.
We may represent this composite event in EC with fluent-value pair $moving(P_1,P_2)\val\true$.
We have $\initiatedAt(moving(P_1,P_2)\val\true, T)$ if $P_1$ and $P_2$ are walking close together with similar orientation at time $T\in\naturals$, and $\terminatedAt(moving(P_1,P_2)\val\true, T)$ if $P_1$ and $P_2$ are no longer close to each other at $T$.
EC derives whether $moving(P_1,P_2)\val\true$ holds at $T$ with these rules:
\begin{align}
&
\begin{mysplit}\label{eq:holdsAt_moving1}
     \holdsAt(moving(P_1,P_2)\val\true, T)\leftarrow\\ 
     \quad \initiatedAt(moving(P_1,P_2)\val\true, T\minus 1).
\end{mysplit}\\[-2pt]
&
\begin{mysplit}\label{eq:holdsAt_moving2}
    \holdsAt(moving(P_1,P_2)\val\true, T) \leftarrow\\
    \quad  \holdsAt(moving(P_1,P_2)\val\true, T\minus 1),\\
    \quad  \nbf\ \terminatedAt(moving(P_1,P_2)\val\true, T\minus 1). 
\end{mysplit}
\end{align}
Rules \eqref{eq:holdsAt_moving1}--\eqref{eq:holdsAt_moving2} express EC inertia for $moving(P_1,P_2)\val\true$.
$moving(P_1,P_2)\val\true$ holds at $T$ if it was initiated at the previous time-point $T\minus 1$ (rule \eqref{eq:holdsAt_moving1}), or if it held at $T\minus 1$ and was not terminated at $T\minus 1$ (rule \eqref{eq:holdsAt_moving2}).
\end{example}

EC frameworks traditionally  evaluate inertia sequentially over time, yielding linear complexity in the length of the timeline.
We reformulate inertia evaluation as an `all-prefix-sums' computation which admits a parallel algorithm, called parallel-scan, whose longest sequence of dependent operations is logarithmic in the length of the timeline~\cite{blelloch1990prefix}.
As a result, running this algorithm on a modern GPU leads to significantly more efficient inertia evaluation than the sequential algorithms used in state-of-the-art EC frameworks.
Parallel-scan has been used to parallelise several temporal reasoning tasks, such as inference in HMMs~\cite{DBLP:journals/tsp/HassanSG21}, Bayesian filtering~\cite{DBLP:journals/tac/SarkkaG21}, and training linear RNNs~\cite{DBLP:conf/iclr/MartinC18}.

Recent work has mapped EC inference into tensor operations, enabling all fluent groundings to be handled in parallel~\cite{tsilionis2024,tsilionis2025tensor}.
We contribute a complementary parallelisation mechanism across the time dimension. 
%

We make the following \textbf{contributions}.
\textbf{First}, we formulate EC inertia as an all-prefix-sums computation, which the parallel-scan algorithm solves in logarithmic time on a modern GPU.
\textbf{Second}, we demonstrate that the inertia axioms found in tensor-based and probabilistic EC variants can also be expressed as all-prefix-sums computations that can be solved by parallel-scan, leading to similar efficiency benefits.
%
%
\textbf{Third}, we provide a reproducible empirical evaluation on synthetic and real data, comparing against state-of-the-art EC engines.
Our results show that parallelising inertia evaluation over large timelines yields speedups of one to two orders of magnitude compared to sequential counterparts across different EC variants.

%
%

\section{Background}\label{sec:background}

\subsection{Event Calculus}\label{sec:ec}
We use a logic programming formulation of the Event Calculus (EC).
We introduce the relevant EC concepts primarily via examples; see~\cite{rtecarrow} for a detailed formal account.
%
%
EC is a typed formalism with types for events, fluents, and time-points. 
The time model is linear with time-points $T\in \naturals$.
$\happensAt(E, T)$ denotes that event $E$ occurs at $T$ and $\holdsAt(F\val V, T)$ denotes that fluent $F$ has value $V$ at $T$.
Given a set of ground $\happensAt$ atoms, the task is to compute the values of fluents at each time-point, i.e., ground $\holdsAt$ atoms.
The first step is to derive the initiations and the terminations of each fluent-value pair (FVP).
\begin{example}[Activity Recognition]\label{ex:ar}
Continuing Example \ref{ex:inertia}, we define $\initiatedAt(moving(P_1,P_2)\val\true, T)$, i.e., the time-points $T$ where fluent $moving(P_1,P_2)$ is assigned value $\true$, and $\terminatedAt(moving(P_1,P_2)\val\true, T)$, i.e., the time-points $T$ where $moving(P_1,P_2)$ stops having value $\true$.
We assume a symbolic representation of video content which includes simple activities as events, and composite activities and contextual information as FVPs.
Event $walking(P_1)$, e.g., denotes that $P_1$ is walking, while FVP $close(P_1, P_2)\val\true$ denotes that $P_1$ and $P_2$ are close.
%
\begin{align} 
    & \begin{mysplit}\label{eq:init_moving}
    \initiated{moving(P_1, P_2)}{\true}{T} \leftarrow\\
    \quad    \happens{walking(P_1)}{T},\\
    \quad    \happens{walking(P_2)}{T},\\
    \quad    \holds{close(P_1, P_2)}{\true}{T},\\
    \quad    \holdsAt(similarOrientation(P_1,P_2)\val\true,T).
    \end{mysplit}\\
    & \begin{mysplit}\label{eq:term_moving-walk-away}
    \terminated{moving(P_1, P_2)}{\true}{T} \leftarrow\\
    \quad    \happens{walking(P_1)}{T},\\
    \quad    \holds{close(P_1, P_2)}{\false}{T}.\\
    \end{mysplit} 
\end{align}
%
Rule \eqref{eq:init_moving} states that $moving(P_1,P_2)$ is assigned value $\true$ when $\mathit{P_1}$ and $\mathit{P_2}$ are walking together with a similar orientation.
Rule \eqref{eq:term_moving-walk-away} expresses that FVP $moving(P_1,P_2)\val\true$ is terminated when $P_1$ is walking, and $P_1$ and $P_2$ are no longer close together, i.e., $P_1$ walks away from $P_2$.

In general, an FVP may be defined by several rules.
Rules \eqref{eq:init_moving}--\eqref{eq:term_moving-walk-away}, e.g., need not be exhaustive and could be augmented with a variant of rule \eqref{eq:term_moving-walk-away} where $P_2$ walks away from $P_1$.
\end{example}

The rules in Example \ref{ex:ar} allow us to compute the initiation and termination time-points of $moving(P_1,P_2)\val\true$. 
Using these time-points, we may then compute the time-points where $moving(P_1,P_2)\val\true$ holds by applying the rules defining inertia for $moving(P_1,P_2)\val\true$ in Example \ref{ex:inertia}.

We focus on an EC variant where inertia applies to all FVPs $F\val V$, and thus we use an FVP-agnostic formulation:
\begin{align}
&
\begin{mysplit}\label{eq:holdsAt1_discrete_inertia}
     \holdsAt(F\val V, T)\leftarrow
     \initiatedAt(F\val V, T\minus 1).
\end{mysplit}\\[-2pt]
&
\begin{mysplit}\label{eq:holdsAt2_discrete_inertia}
    \holdsAt(F\val V, T) \leftarrow\\
    \quad  \holdsAt(F\val V, T\minus 1),\\
    \quad  \nbf\ \terminatedAt(F\val V, T\minus 1).
\end{mysplit}
\end{align}

FVPs may depend on other FVPs (see rule \eqref{eq:init_moving}).
We focus on EC programs where FVP dependencies form a directed acyclic graph.
Following a topological ordering of the graph, we compute the $\holdsAt$ facts of each ground FVP using rules \eqref{eq:holdsAt1_discrete_inertia}--\eqref{eq:holdsAt2_discrete_inertia} once, cache them, and then reuse them when we encounter a $\holdsAt$ condition, such as the ones in rule \eqref{eq:init_moving}.
%
%

%
%

%
%
%
%
%
EC frameworks traditionally evaluate inertia sequentially using (variants of) rules \eqref{eq:holdsAt1_discrete_inertia}--\eqref{eq:holdsAt2_discrete_inertia}.
One common optimisation stores the value of $\holdsAt$ for $F\val V$ at the more recent time-point and then resolves the $\holdsAt$ condition of rule \eqref{eq:holdsAt2_discrete_inertia} through memory retrieval~\cite{skarlatidis_probabilistic_2015,DBLP:journals/artmed/FalcionelliSTMC19}.
%
%
This approach induces a chain of dependent computations through time, yielding linear time complexity over the length of the timeline.

\subsection{All-Prefix-Sums \& Parallel-Scan}\label{sec:parallel_scan}

The canonical all-prefix-sums computation is the cumulative sum of an array: given $[x_1, x_2, \dots, x_n]$, this computation returns $[x_1, x_1\plus x_2, \dots, x_1\plus x_2\plus \dots \plus x_n]$.
Each prefix extends the previous one by a single addition, so this array can be produced in one sequential pass over the input. 
This method, however, introduces a serial dependency between prefixes, making its span, i.e., longest sequence of dependent operations, $\bigo(n)$.
The following example demonstrates that these prefix-sums can be computed via the parallel-scan algorithm, which has span $\bigo(\log n)$~\cite{blelloch1990prefix}.
\begin{example}[Parallel-scan over Integer Summation]
\label{ex:scan_sum}
Consider input array $[3, 1, 7, 0, 4, 1, 6, 3]$ ($n\val 8$). 
Table \ref{tbl:parallel-scan_sum} outlines the execution of parallel-scan for this input and operator $+$.
Parallel-scan consists of three phases: up-sweep, clear and down-sweep.
The up-sweep phase pairs adjacent array elements and applies $+$ to each pair. 
Each computed sum is written to the array position of the second element in the pair.
This process is repeated recursively until the total sum of the input array is computed, which coincides with the last element of the all-prefix-sums array.
Figure \ref{fig:sweep_trees_sum} (left) depicts the up-sweep as computations over a binary tree.
%
%
The boxed entries in Table \ref{tbl:parallel-scan_sum} indicate the array positions updated in each round.
Consequently, after the up-sweep, some array positions contain partial sums of contiguous elements of the input.
The down-sweep then uses these partial sums to compute the remaining elements of the all-prefix-sums array.

\begin{table}
\centering
\footnotesize
\begingroup
 \fontsize{8.5}{10}\selectfont
  \setlength{\tabcolsep}{2.5pt}
  \renewcommand{\arraystretch}{0.8}
  {\setlength{\fboxsep}{0.65pt}%
   \renewcommand{\bx}[1]{\fbox{\ensuremath{#1}}}
    \begin{NiceTabular}{c *{8}{c}}[cell-space-top-limit=1pt, cell-space-bottom-limit=1pt]
      & \multicolumn{8}{c}{\textbf{Vector in memory}} \\
      \midrule
                    & \bx{3} & \bx{1} & \bx{7} & \bx{0} & \bx{4} & \bx{1} & \bx{6} & \bx{3} \\
      \multirow{3}{*}{\rotatebox[origin=c]{90}{\hspace{+5pt}\textbf{up}}}
                    & $3$ & \bx{4} & $7$ & \bx{7}  & $4$ & \bx{5}  & $6$ & \bx{9}  \\
                    & $3$ & $4$    & $7$ & \bx{11} & $4$ & $5$     & $6$ & \bx{14} \\
                    & $3$ & $4$    & $7$ & $11$    & $4$ & $5$     & $6$ & \bx{25} \\
      \midrule
      \rotatebox[origin=c]{90}{\hspace{0pt}\textbf{clr}} & $3$ & $4$ & $7$ & $11$ & $4$ & $5$ & $6$ & \bx{0} \\
      \midrule
      \multirow{3}{*}{\rotatebox[origin=c]{90}{\hspace{-1pt}\textbf{down}}}
                    & $3$    & $4$    & $7$ & \bx{0}  & $4$ & $5$     & $6$ & \bx{11} \\
                    & $3$    & \bx{0} & $7$ & \bx{4}  & $4$ & \bx{11} & $6$ & \bx{16} \\
                    & \bx{0} & \bx{3} & \bx{4} & \bx{11} & \bx{11} & \bx{15} & \bx{16} & \bx{22} \\
    \end{NiceTabular}
    }
    \endgroup
  \caption{Parallel-scan with $+$ over the input array in Example \ref{ex:scan_sum}. Boxes denote the updates in each step.} 
  \label{tbl:parallel-scan_sum}  
\end{table}
\begin{figure}
\centering
\includegraphics[width=\linewidth]{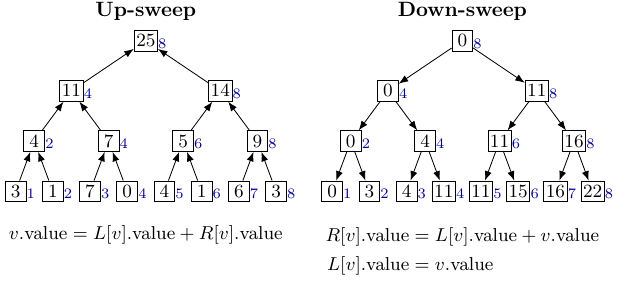}
\caption{Tree representation of computations in Table \ref{tbl:parallel-scan_sum}. The number on the right of each node denotes the index of the array element where the result of the operation is written.}
\label{fig:sweep_trees_sum}
\end{figure}

Before the down-sweep, the clear step replaces the last element of the array with the identity element of $+$, i.e., $0$.
The down-sweep first splits the array into two equal halves, $arr_1$ and $arr_2$; let $y$ and $z$ denote the values in the last elements of $arr_1$ and $arr_2$.
%
%
It then replaces the last element of $arr_1$ with $z$ and the last element of $arr_2$ with $y\plus z$.
The down-sweep works recursively on $arr_1$ and $arr_2$ until single-element arrays are reached.
%
%
Figure \ref{fig:sweep_trees_sum} (right) depicts the down-sweep as computations over a binary tree.

The final array contains the first $n\minus 1$ all-prefix-sums of the input elements shifted by one element to the right.
For example, the fifth element of the array, i.e., $11$, is equal to the sum of the four first elements of the input array, i.e., $3$, $1$, $7$ and $0$.
As a result, this array, together with the total sum computed by the up-sweep, comprise the all-prefix-sums array of the input with operator $+$.
\end{example}
Parallel-scan was applicable in Example \ref{ex:scan_sum} because $(\integers, \plus, 0)$ is a monoid, i.e., $\plus$ is associative and has identity element $0$. 
Associativity lets parallel-scan reorganise the prefix computations into the up- and down-sweep trees. 
The identity element is required by the clear step~\cite{blelloch1990prefix}. 
\begin{definition}[All-Prefix-Sums Array]\label{def:allprefixsums}
Consider array $[x_1, x_2, \dots, x_n]$, $x_i\in M$, and operator $\otimes$: $M\times M\mapsto M$.
The all-prefix-sums array is:
\begin{equation*}
[x_1,\, x_2 \otimes x_1,\, \dots,\, x_n \otimes x_{n\minus 1} \otimes \dots \otimes x_1] \qedhere
\end{equation*}
\end{definition}
\begin{restatable}[All-Prefix-Sums via Parallel-Scan~\citep{blelloch1990prefix}]{proposition}{allprefixsums}\label{prop:allprefixsums}
Let $(M, \otimes, e)$ be a monoid and $[x_1, x_2, \dots, x_n]$ an array with $x_i\in M$.
Parallel-scan computes the all-prefix-sums array with span $\bigo(\log n)$. 
%
%
\end{restatable}
Parallel-scan has span $\bigo(\log n)$, since its longest sequence of dependent operations is equal to the height of the sweep trees, which is $\log n$ (see Figure \ref{fig:sweep_trees_sum}).
The maximum number of independent operations in a round of parallel-scan is $\frac{n}{2}$, occurring in the first step of the up-sweep and in the last step of the down-sweep.
Thus, with $\frac{n}{2}$ processors, the operations in each round can be executed in parallel, yielding $\bigo(\log n)$ total execution time.
In a practical setting with $p<\frac{n}{2}$ processors, the execution time of parallel-scan is $\bigo(\frac{n}{p}\plus \log p)$, with term $\log p$ dominating as $p$ approaches $n$.

\section{Parallel-Scan for EC Inertia Evaluation}
\label{sec:parallel_ec}

\begin{table}[t]
\centering
\footnotesize
\setlength{\tabcolsep}{4pt}
\renewcommand{\arraystretch}{1.12}
\begin{tabularx}{\linewidth}{@{}p{0.17\linewidth}p{0.82\linewidth}X@{}}
\textbf{Notation} & \textbf{Meaning} \\
\midrule
$T$/$\Omega$ & Time-point/Window of $n$ consecutive time-points. \\
$F = V$ & Fluent-value pair (FVP). \\
$\initarray[T]$ & Boolean/prob. value of $\initiatedAt(F\val V, T)$. \\
$\termarray[T]$ & Boolean/prob. value of $\terminatedAt(F\val V, T)$. \\
$\nottermarray[T]$ & $\val 1\minus \termarray[T]$. \\
$\holdsarray[T]$ & Boolean/probability value of $\holdsAt(F\val V, T)$. \\
$\boolrect{T}$/$\probrect{T}$ & Boolean/probabilistic recurrence function at $T$. \\
$\boolrect{(a,b)}$/$\probrect{(a,b)}$ & Recurrence function with parameters $a$ and $b$. \\
$\ecop$/$\pecop$ & Boolean/prob.  parameter composition operator. \\
$(a^*_T,b^*_T)$ & $\val (a_T,b_T)\otimes \cdots\otimes (a_1,b_1)$. \\
\end{tabularx}
\caption{Summary of notation used throughout the paper.}
\label{tbl:notation}
\end{table}

\begin{figure*}[t]
\centering
\begin{minipage}{0.38\textwidth}
\centering
\resizebox{\linewidth}{!}{
  \setlength{\tabcolsep}{2pt}
  {\setlength{\fboxsep}{1.5pt}%
    \begin{NiceTabular}{c *{8}{c}}[cell-space-top-limit=1pt, cell-space-bottom-limit=1pt]
      & \multicolumn{8}{c}{\textbf{Array in memory}} \\
      \midrule
                    & \bx{(1,0)} & \bx{(1,1)} & \bx{(1,0)} & \bx{(0,0)} & \bx{(1,1)} & \bx{(1,0)} & \bx{(1,1)} & \bx{(0,0)} \\
      \multirow{3}{*}{\rotatebox[origin=c]{90}{\textbf{up}}}
                    & $(1,0)$ & \bx{(1,1)} & $(1,0)$ & \bx{(0,0)} & $(1,1)$ & \bx{(1,1)} & $(1,1)$ & \bx{(0,0)} \\
                    & $(1,0)$ & $(1,1)$ & $(1,0)$ & \bx{(0,0)} & $(1,1)$ & $(1,1)$ & $(1,1)$ & \bx{(0,0)} \\
                    & $(1,0)$ & $(1,1)$ & $(1,0)$ & $(0,0)$ & $(1,1)$ & $(1,1)$ & $(1,1)$ & \bx{(0,0)} \\
      \midrule
      \rotatebox[origin=c]{90}{\textbf{clear}} & $(1,0)$ & $(1,1)$ & $(1,0)$ & $(0,0)$ & $(1,1)$ & $(1,1)$ & $(1,1)$ & \bx{(1,0)} \\
      \midrule 
      \multirow{3}{*}{\rotatebox[origin=c]{90}{\hspace{-19pt}\textbf{down}}} & $(1,0)$ & $(1,1)$ & $(1,0)$ & \bx{(1,0)} & $(1,1)$ & $(1,1)$ & $(1,1)$ & \bx{(0,0)} \\
                    & $(1,0)$ & \bx{(1,0)} & $(1,0)$ & \bx{(1,1)} & $(1,1)$ & \bx{(0,0)} & $(1,1)$ & \bx{(0,1)} \\
                    & \bx{(1,0)} & \bx{(1,0)} & \bx{(1,1)} & \bx{(1,1)} & \bx{(0,0)} & \bx{(0,1)} & \bx{(0,1)} & \bx{(0,1)} \\
    \end{NiceTabular}
    }
  }
  \captionof{table}{Parallel-scan over the $(a_T, b_T)$ pairs array of Table \ref{tbl:example}. Boxes denote updated elements.}
  \label{tbl:parallel-scan}
\end{minipage}
\hfill
\begin{minipage}{0.58\textwidth}
\centering
\includegraphics[width=0.9\linewidth]{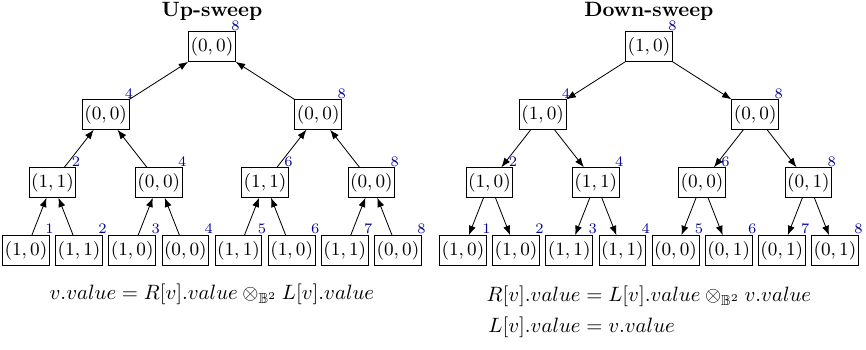}
\captionof{figure}{Tree representation of computations in Table \ref{tbl:example}. The number on the top-right of each node denotes the index of the updated array element.
}
\label{fig:sweep_trees}
\end{minipage}
\end{figure*}

We parallelise EC inference via parallel-scan.
All atoms in an $\initiatedAt$ or $\terminatedAt$ rule refer to the same time-point $T$ (see, e.g., rule \eqref{eq:init_moving}) 
and the values of all fluents occurring in their bodies are present in the cache, owing to the acyclicity assumption.
Therefore, the rules defining an FVP can be evaluated independently at different time-points, yielding an evaluation with span $\bigo(1)$:
%
%
given one processor for each time-point, all of them can be evaluated in parallel over a time window.
Evaluations of rules \eqref{eq:holdsAt1_discrete_inertia}--\eqref{eq:holdsAt2_discrete_inertia}, however, are not independent across time-points, since $\holdsAt(F\val V, T)$ depends on $\holdsAt(F\val V, T\minus 1)$ in rule \eqref{eq:holdsAt2_discrete_inertia}. 
We demonstrate that this recursive definition of $\holdsAt$ can be transformed into an all-prefix-sums computation over a monoid, and is thus solvable by parallel-scan (Proposition \ref{prop:allprefixsums}).

We focus on a single ground FVP $F\val V$ and a time window $\window\val \{1, \dots, n\}$ with $n$ time points.
We assume that the initiation and termination time-points of $F\val V$ have been evaluated and stored in arrays $\initarray$ and $\termarray$.
We use $1$ to express truth and $0$ for falsity; e.g., we have $\initarray[T]\val 1$ if $\initiatedAt(F\val V, T)$ is true, and $\initarray[T]\val 0$ otherwise. 
$\nottermarray[T]$ expresses that $F\val V$ is not terminated at $T$, i.e., $\nottermarray[T]\val 1\minus \termarray[T]$.
Table \ref{tbl:notation} summarises our notation.

Based on rules \eqref{eq:holdsAt1_discrete_inertia}--\eqref{eq:holdsAt2_discrete_inertia}, we compute $\holdsarray$---the Boolean array denoting the time-points where $F\val V$ holds---as follows:
\begin{align}\label{eq:ec_recurrence}
\holdsarray[T] \val \initarray[T\minus 1] \vee (\holdsarray[T\minus 1]\wedge \nottermarray[T\minus 1])\text{, } \forall T\in\window
\end{align}
We assume that $\holdsarray[0]$, $\initarray[0]$ and $\termarray[0]$ are provided. 
%

Given arrays $\initarray$ and $\termarray$, expression \eqref{eq:ec_recurrence} can be written in the form of a recurrence equation.
%
%
$\holdsarray[T]$, where $T\in\window$, can be computed as $\holdsarray[T]\val \boolrect{T}(\holdsarray[T\minus 1])$, where $\boolrect{T}$, i.e., the recurrence function at $T$, is defined as:
\begin{align}
\boolrect{T}(x)\val (\nottermarray[T\minus 1] \wedge x) \vee \initarray[T\minus 1]\text{, } \forall T\in\window \label{eq:affine_boolean} 
\end{align}
%
The recurrence functions defined by expression \eqref{eq:affine_boolean} may differ only on the values of $\nottermarray[T\minus 1]$ and $\initarray[T\minus 1]$; we call $(\nottermarray[T\minus 1], \initarray[T\minus 1])$ the parameter pair of $\boolrect{T}$, which we often denote as $(a_T, b_T)$, where $a_T\val \nottermarray[T\minus 1]$ and $b_T\val \initarray[T\minus 1]$ for brevity. 
Moreover, we often write $\boolrect{(a,b)}$ to denote the recurrence with parameter pair $(a,b)$ for convenience.

Based on expressions \eqref{eq:ec_recurrence}--\eqref{eq:affine_boolean}, we can compute $\holdsarray[T]$ as:
\begin{align}\label{eq:holds_comp}
\holdsarray[T] \val (\boolrect{T} \circ \boolrect{T\minus 1} \circ \dots \circ \boolrect{1})(\holdsarray[0])\text{, } \forall T\in\window 
\end{align}

Expression \eqref{eq:holds_comp} reduces the evaluation of $\holdsarray$ to computing the compositions $\boolrect{T} \circ \boolrect{T\minus 1} \circ \dots \circ \boolrect{1}$ for every $T\in\window$.
Afterwards, all $\holdsarray[T]$ values can be derived in parallel as $(\boolrect{T} \circ \boolrect{T\minus 1} \circ \dots \circ \boolrect{1})(\holdsarray[0])$.
Thus, this step has span $\bigo(1)$.

We reduce the computation of $\boolrect{T} \circ \boolrect{T\minus 1} \circ \dots \circ \boolrect{1}$, $\forall T\in\window$, to an all-prefix-sums computation.
To do this, we encode each function $\boolrect{T}$ as its parameter pair $(a_T,b_T)$, and define a binary operation on parameter pairs that mirrors the composition of their encoded functions.

The composition of two functions whose definitions follow equation \eqref{eq:affine_boolean}, e.g., functions $\boolrect{2}$ and $\boolrect{1}$, leads to a function $\boolrect{2}\circ\boolrect{1}$ that also follows equation \eqref{eq:affine_boolean} and has parameters $(\nottermarray[1]\wedge \nottermarray[0], (\nottermarray[1]\wedge \initarray[0])\vee \initarray[1])$, as we have: 
  \begin{align*}
    &\boolrect{2}\circ \boolrect{1}(x) \val \boolrect{2}\bigl(\boolrect{1}(x)\bigr)\val (\nottermarray[1]\wedge \boolrect{1}(x)) \vee \initarray[1] \\
    &\val (\nottermarray[1]\wedge ((\nottermarray[0]\wedge x)\vee \initarray[0])) \vee \initarray[1]  \\
    &\val ((\nottermarray[1]\wedge \nottermarray[0])\wedge x) \vee ((\nottermarray[1] \wedge \initarray[0]) \vee \initarray[1]) \\ 
    &\val \boolrect{(\nottermarray[1]\wedge \nottermarray[0], (\nottermarray[1]\wedge \initarray[0])\vee \initarray[1])}
  \end{align*}
Thus, we use the following operator on Boolean parameter pairs to encode the composition of recurrence functions.
\begin{definition}[Parameter Pair Composition]\label{def:composition_parameters}
Consider parameter pairs $(a_i,b_i), (a_j,b_j)\in\booleanpairs$. The composition operator over parameter pairs $\ecop: \booleanpairs\times\booleanpairs \to \booleanpairs$ is:
\begin{equation*}
  (a_j,b_j)\ecop(a_i,b_i)\val (a_j\wedge a_i,(a_j\wedge b_i)\vee b_j). \tag*{\qedhere}
\end{equation*}
\end{definition}
\begin{restatable}[Recurrence Composition via Parameter Pair Composition]{proposition}{compositionequivalence}
  \label{prop:composition}
  For each $(a_i,b_i),(a_j,b_j)\in\booleanpairs$, we have: 
  \begin{align*} 
  \boolrect{(a_j,b_j)}\circ \boolrect{(a_i,b_i)} \val \boolrect{(a_j,b_j)\ecop (a_i,b_i)} \tag*{\qedhere}
  \end{align*}
\end{restatable}
\noindent The proofs of all propositions and theorems are provided in Appendix \ref{sec:proofs}. 

Based on Proposition \ref{prop:composition}, we then have:
\begin{align*}
(\boolrect{T} \circ \boolrect{T\minus 1} \circ \dots \circ \boolrect{1})(x)\val \boolrect{(a_T, b_T)\ecop \dots \ecop (a_1,b_1)}(x) \tag*{\qedhere}
\end{align*}
Thus, computing $\boolrect{T} \circ \boolrect{T\minus 1} \circ \dots \circ \boolrect{1}$ for every $T\in\Omega$ reduces to computing the all-prefix-sums array: 
\begin{align}
&[(\astar_1, \bstar_1), \dots, (\astar_n, \bstar_n)]\text{, where:} \\
(\astar_T, \bstar_T) &\val (a_T, b_T)\ecop \dots \ecop (a_1, b_1)\text{, } \forall T\in\window \label{eq:abstar}
\end{align}
%
%
%
Given parameter pairs $(\astar_T, \bstar_T)$, we can compute all values of $\holdsarray$ as $\holdsarray[T]\val \boolrect{(\astar_T,\bstar_T)}(\holdsarray[0])$ with span $\bigo(1)$.
To compute $(\astar_T, \bstar_T)$, $\forall T\in\window$, using parallel-scan, $\ecop$ must be associative and have an identity element, used in the `clear' step of parallel-scan.
In other words, $\ecop$ must form a monoid.
%
\begin{restatable}[EC Inertia Monoid]{proposition}{ecmonoid}
  \label{prop:ec_monoid}
$(\booleanpairs,\ecop,(1,0))$ is a monoid, i.e., operator $\ecop$ is associative and $(1,0)$ is the identity element of $\ecop$. 
\end{restatable}
\begin{table}[h]
  \centering
  \fontsize{8.5}{10}\selectfont
  \setlength{\tabcolsep}{3pt}
  \begin{NiceTabular}{l c !{\hspace{2pt}} *{8}{c}}[cell-space-top-limit = 1pt, cell-space-bottom-limit = 1pt]
      $T$                    & 0 & 1     & 2     & 3     & 4     & 5     & 6     & 7     & 8 \\
      \midrule
      $\initarray[T]$        & 0 & 1     & 0     & 0     & 1     & 0     & 1     & 0     & 0 \\
      $\nottermarray[T]$     & 1 & 1     & 1     & 0     & 1     & 1     & 1     & 0     & 1 \\
      $(a_T, b_T)$            & - & (1,0)     & (1,1)     & (1,0)    & (0,0)    & (1,1)     & (1,0)     & (1,1)     & (0,0) \\
      $(\astar_T, \bstar_T)$ & - & (1,0) & (1,1) & (1,1) & (0,0) & (0,1) & (0,1) & (0,1) & (0,0) \\
      $\holdsarray[T]$       & 0 & 0     & 1     & 1     & 0     & 1     & 1     & 1     & 0 \\
      \CodeAfter
        \tikz \draw[dashed, thin] (1-|3) -- (last-|3);
    \end{NiceTabular}
  \caption{$\holdsarray$ array computation via parallel-scan.}
  \label{tbl:example}
\end{table}

\begin{example}[Parallel-scan over $\ecop$]
\label{ex:scan_ecop}
Consider window $\window\val [8]$, and the input arrays $\initarray$ and $\nottermarray$ and values $\initarray[0]$, $\nottermarray[0]$ and $\holdsarray[0]$ shown in Table \ref{tbl:example}.
We compute pairs $(a_T,b_T)$ as $(\nottermarray[T\minus 1], \initarray[T\minus 1])$ with span $\bigo(1)$ (see the fourth line of Table \ref{tbl:example}).
Then, we use parallel-scan over the $(a_T, b_T)$ pairs array to compute the $(\astar_T, \bstar_T)$ pairs array (expression \eqref{eq:abstar}).

Table \ref{tbl:parallel-scan} outlines the execution of parallel-scan.
The procedure is analogous to the summation case (Example \ref{ex:scan_sum}); the main difference is that each occurrence of $\plus$ is replaced by $\ecop$.
The up-sweep phase of parallel-scan combines adjacent array elements with $\ecop$ until it computes the total $\ecop$-sum of the input, namely pair $(\astar_8, \bstar_8)$ (see Figure \ref{fig:sweep_trees} (left)).
In the clear step, the last element of the array is set to $(1,0)$, i.e., the identity element of $\ecop$ (see Proposition \ref{prop:ec_monoid}).
The down-sweep also follows the summation case, except that $\ecop$ replaces $\plus$. 
%
%
Since $\ecop$ is non-commutative, we ensure that the higher-index aggregate in the last cell of the first sub-array is placed as the left operand, matching the order of parameter pair composition in expression \eqref{eq:abstar}.
After the down-sweep, the first seven entries of the all-prefix-sums array are obtained from the final array state, while the last entry is the value computed at the end of the up-sweep phase.
\end{example}

%

\begin{restatable}[Equivalence to Sequential EC Inertia Evaluation]{theorem}{ecopcorrectness} \label{thm:ecop_correctness}
Evaluating $\holdsarray[T]$ via parallel-scan yields the same results as its sequential evaluation via rules \eqref{eq:holdsAt1_discrete_inertia}--\eqref{eq:holdsAt2_discrete_inertia}.
\end{restatable}

\textbf{Tensor-based EC.}~Our approach generalises to the formalisation of EC in tensor spaces used in Tensor-EC~\cite{tsilionis2024}.
For each FVP, Tensor-EC uses three tensors to represent all possible groundings of $\initiatedAt$, $\terminatedAt$, and $\holdsAt$.
Consider, e.g., a set $C$ with $m$ constants, a window $\window\val \{1, \dots, n\}$, a fluent $F(X,Y)$, where $X$ and $Y$ range over $C$, and a value $V$ of $F(X,Y)$.
$\holdsAt(F(X,Y)\val V, T)$ has $m^2n$ different groundings, one for each joint substitution of $X$, $Y$ and $T$. 
Tensor-EC captures these groundings using a tensor $h$ with dimensions $m{\times} m{\times} n$, where $\holdselem{X}{Y}{T}\val 1$ if $\holdsAt(F(X, Y)\val V, T)$ is true, and $\holdselem{X}{Y}{T}\val 0$ otherwise. 
Using tensors with elements $\initelem{X}{Y}{T}$ and $\nottermelem{X}{Y}{T}$ to denote the groundings of $\initiatedAt(F(X,Y)\val V, T)$ and `$\nbf\ \terminatedAt(F(X,Y)\val V, T)$', we have:
\begin{align*}
\holdselem{X}{Y}{T}{\val} \initelem{X}{Y}{T{\minus} 1}{\vee}
(\holdselem{X}{Y}{T{\minus} 1}{\wedge} \nottermelem{X}{Y}{T{\minus} 1}).
\end{align*}
This equation captures one recurrence equation \eqref{eq:ec_recurrence} for each pair of constants in $C$, denoting that elements $\holdselem{X}{Y}{T}$, for all $X,Y\in C$ and $T\in\Omega$, can be computed with $m^2$ parallel-scans, i.e., one for each combination of constants $X$ and $Y$.
These scans can be executed in parallel, thus computing all values of $\holdselem{X}{Y}{T}$ with span $\bigo(\log n)$.

\begin{restatable}[Equivalence to Tensor-EC Inertia Evaluation]{theorem}{tensorcorrectness} \label{thm:tensor_correctness}
%
%
Evaluating $\holdselem{X}{Y}{T}$ with a parallel-scan for each combination of $X$ and $Y$ constants yields the same results as the tensor operations used in Tensor-EC~\cite{tsilionis2024}.
%
%
\end{restatable}
%
Note that Tensor-EC, as formulated by \citet{tsilionis2024}, adds a `$\nbf\ \terminatedAt(F\val V, T\minus 1)$' condition to rule \eqref{eq:holdsAt1_discrete_inertia}, which alters the behaviour of inertia only when $F\val V$ is concurrently initiated and terminated.
This merely redefines $b_T$ as $\initarray[T\minus 1]\wedge \nottermarray[T\minus 1]$, leaving every requirement of parallel-scan intact.
For consistency, we use rule \eqref{eq:holdsAt1_discrete_inertia} across all EC variants and throughout the experimental evaluation.

\section{Parallel-Scan for Probabilistic EC} \label{sec:probec}

Our approach generalises to probabilistic EC variants.
One such variant is Prob-EC, which uses EC reasoning over noisy input events to compute the probabilities of FVPs over time~\cite{DBLP:journals/tplp/SkarlatidisAFP15}.
It receives as input $\happensAt$ facts with attached probabilities and derives the probability of $\holdsAt(F\val V, T)$ for each FVP $F\val V$ and time-point $T$.
To do this, Prob-EC first computes the probabilities of $\initiatedAt(F\val V, T\minus 1)$ and $\terminatedAt(F\val V, T\minus 1)$ by applying probabilistic logic programming inference~\cite{FIERENS_2014} over the rules defining $F\val V$ (see, e.g., rules \eqref{eq:init_moving}--\eqref{eq:term_moving-walk-away}).
Subsequently, it computes the probability of $\holdsAt(F\val V, T)$ via the inertia axiom in rules \eqref{eq:holdsAt1_discrete_inertia}--\eqref{eq:holdsAt2_discrete_inertia}.
%
%
%
We formulate the computation of the probability of $\holdsAt(F\val V, T)$ as a recurrence function.
In the following, $\prob(l)$ denotes the probability of literal $l$, and $\holdsshort$, $\initshort$, $\termshort$ and $U$ are shorthands for $\holdsAt$, $\initiatedAt$, $\terminatedAt$ and $F\val V$.

\begin{align}\label{eq:h_prob_complex}
\begin{split}
&\prob(\holdsshort(U, T)) \val \prob(\initevent{\vee} (\holdsevent{\wedge} \neg\termevent)) \\
&\val\prob(\initevent){\plus} \prob(\holdsevent{\wedge} \neg\termevent) \\
&\quad\minus \prob(\initevent\wedge \holdsevent\wedge \neg\termevent) \\
&\val \prob(\initevent)\plus \prob(\holdsevent)\prob(\neg\termevent) \\
&\quad{\minus} \prob(\holdsevent)\prob(\initevent{\wedge} \neg\termevent)
\end{split}
\raisetag{2.8\baselineskip}
\end{align}
For the last equality to hold, we assume that the initiation and termination rules of $F\val V$ contain only $\happensAt$ conditions in their bodies.
Then $\initevent$ and $\neg\termevent$ depend solely on events time-stamped $T\minus 1$, whereas $\holdsevent$ depends, through inertia (rules \eqref{eq:holdsAt1_discrete_inertia}--\eqref{eq:holdsAt2_discrete_inertia}), only on events time-stamped before $T\minus 1$.
These two event sets are disjoint, making $\holdsevent$ independent from $\initevent$ and $\neg\termevent$.
Prob-EC relies on the same assumption for efficiency: it caches the probability of $\holdsevent$, which effectively summarises the past, allowing input event probabilities from earlier time-points to be discarded from memory.

We use $\pinitarray[T]$, $\pnottermarray[T]$ and $\pinitnottermarray[T]$ to denote the probabilities of $\initiatedAt(F\val V, T)$, `$\nbf\ \terminatedAt(F\val V, T)$' and their conjunction. 
Thus, $\pinitarray[T],\pnottermarray[T],\pinitnottermarray[T]\in [0,1]\subseteq\positivereals$.
Equation~\eqref{eq:h_prob_complex} leads to the following recurrence:
\begin{align}
\begin{split}
\pholdsarray[T]\val& (\pnottermarray[T\minus 1]\minus \pinitnottermarray[T\minus 1])\pholdsarray[T\minus 1]\plus \pinitarray[T\minus 1] \label{eq:h_prob_simple}
\end{split}
\end{align}

%
Similar to the Boolean case, we reformulate expression \eqref{eq:h_prob_simple} as a recurrence equation. 
$\pholdsarray[T]$ can be computed as $\pholdsarray[T]\val \probrect{T}(\pholdsarray[T\minus 1])$, where $\probrect{T}$ is defined as:  
\begin{align} \label{eq:affine_prob} 
\probrect{T}(x)\val(\pnottermarray[T\minus 1]\minus \pinitnottermarray[T\minus 1])x \plus \pinitarray[T\minus 1] 
\end{align}
We often write $\probrect{(a_T,b_T)}$ to denote the recurrence with parameters $a_T\val \pnottermarray[T\minus 1]\minus \pinitnottermarray[T\minus 1]$ and $b_T\val\pinitarray[T\minus 1]$.

Based on expression \eqref{eq:affine_prob}, $\pholdsarray[T]$ can be computed as:
\begin{align}\label{eq:pholds_comp}
\pholdsarray[T] \val (\probrect{T} \circ \probrect{T\minus 1} \circ \dots \circ \probrect{1})(\pholdsarray[0])
\end{align}
We reduce the computation of $\probrect{T} \circ \probrect{T\minus 1} \circ \dots \circ \probrect{1}$, $\forall T\in\window$, to an all-prefix-sums computation. 
We encode each function $\probrect{T}$ as its parameter pair $(a_T, b_T)$.
Composing two functions $\probrect{2}$ and $\probrect{1}$ leads to a function following equation \eqref{eq:affine_prob} with parameters $(\pnottermarray[1]\minus \pinitnottermarray[1])(\pnottermarray[0]\minus \pinitnottermarray[0])$ and $(\pnottermarray[1]\minus \pinitnottermarray[1])\pinitarray[0]\plus \pinitarray[1]$.
Thus, the following operator corresponds to recurrence function composition.
\begin{definition}[Probability Pair Composition]\label{def:composition_probabilities}
Consider $(a_i,b_i), (a_j,b_j)\in \realpairs$. The composition operator over probability pairs $\pecop: \realpairs\times \realpairs\to \realpairs$ is:
\begin{equation*}
  (a_j,b_j)\pecop(a_i,b_i)\val (a_ja_i,a_jb_i\plus b_j). \tag*{\qedhere}
\end{equation*}
\end{definition}

\begin{restatable}[Recurrence Composition via Probability Pair Composition]{proposition}{probcompositionequivalence}
  \label{prop:prob_composition}
  For any $(a_i,b_i),(a_j,b_j)\in\realpairs$, we have: 
  \begin{align*} 
  \probrect{(a_j,b_j)}\circ \probrect{(a_i,b_i)} \val \probrect{(a_j,b_j)\pecop (a_i,b_i)} \tag*{\qedhere}
  \end{align*}
\end{restatable}

\noindent Based on Proposition \ref{prop:prob_composition}, we have:
\begin{align*}
(\probrect{T} {\circ} \probrect{T\minus 1} {\circ} \dots {\circ} \probrect{1})(x)
{\val}
\probrect{(a_T, b_T)\pecop \dots \pecop (a_1,b_1)}(x) \tag*{\qedhere}
\end{align*}

Thus, computing $\boolrect{T} \circ \boolrect{T\minus 1} \circ \dots \circ \boolrect{1}$, $\forall T{\in}\Omega$, reduces to computing the all-prefix-sums array $[(\astar_1, \bstar_1), \dots, (\astar_n, \bstar_n)]$, where:
\begin{align}\label{eq:abstarprob}
(\astar_T, \bstar_T) &\val (a_T, b_T)\pecop \dots \pecop (a_1, b_1)\text{, } \forall T\in\window 
\end{align}
$\pecop$ forms a monoid, meaning that the array of $(\astar_T, \bstar_T)$ elements can be computed by parallel-scan.

\begin{restatable}[Prob-EC Inertia Monoid]{proposition}{pecmonoid}
  \label{prop:pec_monoid}
$(\realpairs,\pecop,(1,0))$ is a monoid, i.e., operator $\pecop$ is associative and $(1,0)$ is the identity element of $\pecop$. 
\end{restatable}
\begin{restatable}[Equivalence to Prob-EC Inertia Evaluation]{theorem}{pecopcorrectness} \label{thm:pecop_correctness}
Evaluating $\holdsarray[T]$ via parallel-scan yields the same results as its evaluation in Prob-EC~\cite{DBLP:journals/tplp/SkarlatidisAFP15}.
\end{restatable}
\textbf{Tensor-Based Probabilistic EC.}~Our approach is also applicable to the tensor space formulation of Prob-EC used in Tensor-pEC~\cite{tsilionis2025tensor}.
This framework was developed as an extension of Tensor-EC, where the tensors representing all possible groundings of the atoms for some FVP contain probabilities instead of Boolean values.
Similar to the relation between EC and Tensor-EC in the Boolean case, inference in Tensor-pEC produces the same results as applying recurrence \eqref{eq:h_prob_simple} once for each possible substitution of the arguments of a fluent with constants.
For a domain with $m$ constants and a window $\window\val \{1, \dots, n\}$, this reduces to $m^2$ parallel-scans with operator $\pecop$, which may be run in parallel, leading to span $\bigo(\log n)$.

\begin{restatable}[Equivalence to Tensor-pEC Inertia Evaluation]{theorem}{probtensorcorrectness} \label{thm:prob_tensor_correctness}
%
%
Evaluating $\pholdselem{X}{Y}{T}$ with a parallel-scan for each combination of $X$ and $Y$ constants yields the same results as the tensor operations in Tensor-pEC~\cite{tsilionis2025tensor}.
%
%
\end{restatable}

\section{Experimental Evaluation}\label{sec:experiments}

\subsection{Experimental Setup}\label{sec:setup}

\textbf{Datasets.}~We used both synthetic and real data.
We generated synthetic initiation and termination arrays for a toy FVP $F(X,Y)\val V$ by sampling time-points at rate $0.1$, reflecting the relative sparsity of composite event occurrences, and pairing them so that each initiation is followed by a strictly later termination.
In the probabilistic case, we attached to each sampled initiation and termination a probability drawn uniformly from $[0.1, 0.4]$, modelling moderate uncertainty without producing near-deterministic probabilities. 

For real data, we used the CAVIAR activity recognition dataset\footnote{\url{https://groups.inf.ed.ac.uk/vision/DATASETS/CAVIAR}} and the Brest maritime monitoring dataset~\cite{ray2019Brest}.
CAVIAR contains frame-level annotations of activities like walking, meeting and fighting.
Brest contains events derived from AIS signals emitted by $\approx$5K vessels sailing near the port of Brest, France over six months.
We also used the probabilistic variants of~\cite{DBLP:journals/ijar/MantenoglouAP23}, where event probabilities were sampled from a Gamma distribution (CAVIAR) or calculated based on vessel distance from the nearest signal receiver (Brest).
We used Tensor-EC and Tensor-pEC over these datasets to derive FVP initiation and termination information, which served as input for our experiments.
We ensured the patterns have the form required for expression \eqref{eq:h_prob_complex} to hold (see Section \ref{sec:probec}).
The reasoning task was to compute $\holdsAt(F\val V, T)$ for every ground FVP $F\val V$ and time-point $T$ of the domain.
CAVIAR and Brest include $495$ and $11{,}020$ ground FVPs, respectively.

\textbf{Competing Systems.}~We compared our approach (``\parec'') with ``\seqec'', i.e., a sequential baseline evaluating Boolean recurrence \eqref{eq:ec_recurrence} and probabilistic recurrence \eqref{eq:h_prob_simple} in ascending time order while caching the latest value of $\holdsarray$ to avoid re-computations ($\bigo(n)$ work and span).
We also compared against Tensor-EC and Tensor-pEC.

\textbf{Environment.}~We used a workstation with an Intel i9-13900KS CPU (24 cores and 32 hardware threads), 96GB RAM, and an RTX 4090 GPU (24GB, 16,384 CUDA cores) under Ubuntu 24.04.
\seqec\ and \parec\ used JAX 0.10.0 on CUDA 12.9, and were evaluated on both the CPU and the GPU.
Tensor-EC and Tensor-pEC used SciPy 1.17.1 (using its highly optimised sparse linear algebra routines),
and were executed only on the CPU, since they are CPU-oriented implementations.
We made sure that all runs on the CPU were competitive by allowing SIMD vectorisation or CPU multithreading. 
For each experiment, we report mean and standard deviation over $30$ runs after $5$ warm-up runs.
All reported times are in milliseconds.
We terminated early all experiments that exceeded $10$ seconds.
The code for reproducing our experiments is available online\footnote{\url{https://github.com/Periklismant/parallel-ec}}.

\subsection{Experimental Results}\label{sec:results}

\begin{figure}[t]
\centering
\includegraphics[width=0.95\linewidth]{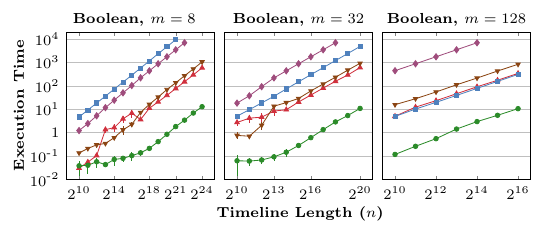}\\[-2pt]
\includegraphics[width=.8\linewidth]{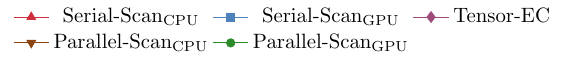}
\caption{Results on synthetic Boolean data. Missing data points denote executions exceeding our $10$-second threshold.}
\label{fig:synthetic_boolean}
\end{figure}

\begin{figure}[t]
\centering
\includegraphics[width=0.95\linewidth]{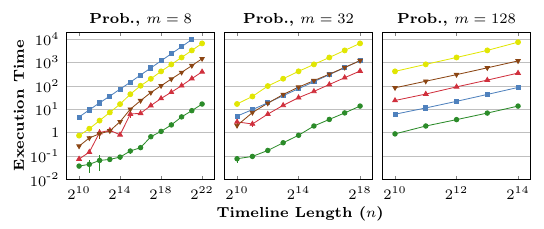}\\[-2pt]
\includegraphics[width=.8\linewidth]{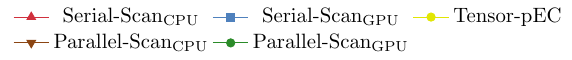}
\caption{Results on synthetic probabilistic data.}
\label{fig:synthetic_prob}
\end{figure}

In our first set of experiments, we compared \parec, \seqec, Tensor-EC and Tensor-pEC over synthetic FVP initiations and terminations.
Figures \ref{fig:synthetic_boolean} and \ref{fig:synthetic_prob} present our results over Boolean and probabilistic inputs.
We conducted experiments for increasing values of timeline length $n$ and number of constants $m$, leading to $m^2$ FVPs as groundings of $F(X,Y){\val } V$.
The inputs for each experiment were tensors with shape $n{\times}m{\times}m$. With $m$ fixed, the available memory of our workstation allowed us to run experiments for $n{\leq} \frac{2^{30}}{2^{2(m\minus 1)}}$ (Boolean tensors) and $n{\leq}\frac{2^{28}}{2^{2(m\minus 1)}}$ ($4$-byte float tensors).

Our results show that, when run on the GPU, \parec\ is 1--2 orders of magnitude faster than all competing systems.
\seqec\ is inherently sequential ($\bigo(n)$ span), leaving no parallelism for the GPU to exploit, so it is bound by single-core throughput, where the CPU's individually more powerful cores prevail.
In contrast, \parec's $\bigo(\log n)$ span exposes abundant independent work per round, which the GPU's thousands of cores absorb far more effectively than the CPU's few dozen threads.
Therefore, the runtime of \seqec\ grows linearly in $n$, reflecting its $\bigo(n)$ span, while \parec\ on the GPU follows $\bigo(\frac{n}{p} \plus \log p)$, where $p$ is the number of available processors.
For small to moderate $n$, the $\frac{n}{2}$ independent operations of each parallel-scan round fit within the available CUDA cores, so execution time increases with $\bigo(\log n)$.
Once $n$ grows past the point where the hardware parallelism saturates, the execution time of \parec\ grows linearly in $n$.
%
%
This saturation point shifts to smaller $n$ as $m$ grows: with $m^2$ FVPs per time-point, larger domains supply more independent work and fill the device sooner.
For $m=128$, the $m^2=16{,}384$ FVPs match our GPU's cores, and thus the linear regime spans most of the plotted range.
For $m=8$, growth stays logarithmic until $n{\approx} 2^{18}$.
Similar to \seqec, the sparse linear algebra operations performed by Tensor-EC and Tensor-pEC also have span $\bigo(n)$.
Thus, they scale linearly with $n$ and are outpaced by GPU \parec.

\begin{figure}[t]
\centering
\includegraphics[width=0.95\linewidth]{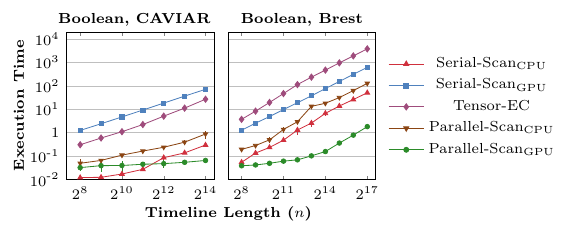}
\caption{Results on real Boolean data. CAVIAR includes 495 ground FVPs and Brest includes 11,020 ground FVPs.}
\label{fig:real_boolean}
\end{figure}

\begin{figure}[t]
\centering
\includegraphics[width=0.95\linewidth]{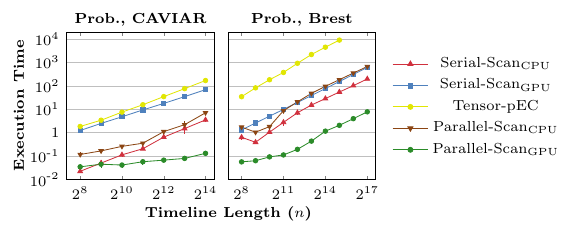}
\caption{Results on real probabilistic data.}
\label{fig:real_prob}
\end{figure}

Our second set of experiments evaluated these frameworks over FVP initiation and termination information derived from real event data and patterns for activity recognition and maritime monitoring.
Figures \ref{fig:real_boolean} and \ref{fig:real_prob} show our results for the Boolean and for the probabilistic case.
The behaviour we observe matches the synthetic case.
\parec\ again attains the lowest runtimes, with the advantage most pronounced on Brest, whose timeline is longer (up to $n\val 2^{17}$). 
On the smaller CAVIAR dataset (up to $n\val 2^{14}$) the gap is narrower. 
Tensor-EC and Tensor-pEC performed relatively better compared to the synthetic case because this data is sparser (${\approx} 97\%$ vs ${\approx} 90\%$ sparsity) and they use sparse tensor optimisation libraries.
In contrast, \seqec\ and \parec\ are oblivious to data sparsity.

Our experiments demonstrated that parallelising inertia evaluation improves reasoning efficiency by 1--2 orders of magnitude over long timelines for both Boolean and probabilistic data.
Although all experiments assumed that FVP initiation and termination information was given, the time required to compute it was much lower than that required by competing systems to evaluate inertia.
For experiments on real probabilistic data with the largest $n$ values ($2^{14}$ for CAVIAR and $2^{17}$ for Brest), Tensor-pEC produced this data in 20ms (CAVIAR) and 6ms (Brest), introducing negligible overhead compared to inertia evaluation.
This computation is equivalent to $m^2n$ arithmetic circuit evaluations~\cite{tsilionis2025tensor}.
To further parallelise EC inference, we may use KLay~\cite{DBLP:conf/iclr/MaeneDM25} to evaluate circuit nodes with the same depth in parallel, thus yielding span equal to circuit depth rather than size.
In Brest, e.g., KLay led to ${\approx}3$ times faster circuit computation than Tensor-pEC---as long as memory was sufficient to compute $m^2n$ circuits in parallel---demonstrating that we can further parallelise EC inference at the level of FVP initiation and termination computation.

\section{Conclusions}

We reformulated inertia evaluation in the Event Calculus to enable the use of parallel-scan, an algorithm with logarithmic span.
We showed that this reformulation applies to Boolean and probabilistic, scalar and tensor-based EC variants alike, yielding the same results as the original sequential algorithms in each case.
We further demonstrated empirically, on synthetic and real data, that GPU-based parallel-scan inertia evaluation yields orders-of-magnitude speedups over sequential EC frameworks.

In general, our reformulation applies to EC frameworks that are point-based, i.e., compute the values of FVPs at each discrete time-point, and employ the inertia axiom of the Discrete Event Calculus~\cite{mueller_2015}.
This assumes no cyclic dependencies among FVPs, which EC frameworks commonly disallow~\cite{DBLP:conf/frocos/Baumgartner21,DBLP:journals/ijar/MantenoglouAP23}.
For instance, our reformulation applies to MLN-EC~\cite{skarlatidis_probabilistic_2015}, a point-based system where input events are Boolean but the initiation and termination rules carry confidence weights.
The weighted rules affect only how the per-time-point initiation and termination scores are computed, leaving the inertia recurrence---and hence its reformulation as a parallel-scan---intact.
%
%
%


As next steps, we plan to investigate parallelisability for other EC inference approaches, such as maximal interval computation for FVPs, in both Boolean~\cite{DBLP:journals/tkde/ArtikisSP15} and probabilistic~\cite{DBLP:journals/ijar/MantenoglouAP23} cases.
Since parallel-scan enables probabilistic EC to run efficiently on the GPU, we plan to couple it with neural event classifiers to build an end-to-end neuro-symbolic complex event recognition framework~\cite{DBLP:journals/vldb/GiatrakosAADG20,DBLP:journals/ai/MarraDMR24}.


\section*{Acknowledgments}

Periklis Mantenoglou and Pedro Zuidberg Dos Martires were supported by the Wallenberg AI, Autonomous Systems and Software Program (WASP) funded by the Knut and Alice Wallenberg Foundation. 
Efthimis Tsilionis and Alexander Artikis were supported by the EU-funded CREXDATA project (No 101092749).

\bibliography{refs}

\clearpage


\appendix

\section{Proofs of Propositions \& Theorems}\label{sec:proofs}


\compositionequivalence*
\begin{proof}
  We have:
  \begin{align*}
    (\boolrect{(a_j,b_j)}\circ \boolrect{(a_i,b_i)})(x)&\val \boolrect{(a_j,b_j)}\bigl(\boolrect{(a_i,b_i)}(x)\bigr) \\
    &\val (a_j\wedge \boolrect{(a_i,b_i)}(x)) \vee b_j  \\
    &\val (a_j\wedge ((a_i\wedge x)\vee b_i)) \vee b_j  \\
              &\val (a_j\wedge (a_i\wedge x) \vee (a_j \wedge b_i)) \vee b_j  \\
              &\val ((a_j\wedge a_i) \wedge x) \vee ((a_j\wedge b_i)\vee b_j)\\
              &\val  \boolrect{(a_j\wedge a_i, (a_j\wedge b_i)\vee b_j)}(x) \\
              &\val  \boolrect{(a_j,b_j)\ecop (a_i,b_i)}(x) \qedhere
  \end{align*}
\end{proof}

\ecmonoid*
\begin{proof}
First, we prove that $\ecop$ is associative.

  Let $(a_i,b_i), (a_j,b_j), (a_k,b_k)\in\mathbb{B}^2$. We have:
  \begin{align*}
    \phantom{{}\val{}}
    &\bigl((a_k,b_k)\ecop(a_j,b_j)\bigr)\ecop(a_i,b_i)
    \\
    \val
    &\bigl(a_k\land a_j,\ (a_k\land b_j)\lor b_k\bigr)\ecop(a_i,b_i)
    \\
    \val
    &\bigl(a_k\land a_j\land a_i,\
       (a_k\land a_j\land b_i)\lor(a_k\land b_j)\lor b_k\bigr)
  \end{align*}
  Moreover, we have:
  \begin{align*}
    \phantom{{}\val{}}
    &(a_k,b_k)\ecop\bigl((a_j,b_j)\ecop(a_i,b_i)\bigr)
    \\
    \val
    &(a_k,b_k)\ecop\bigl(a_j\land a_i,\ (a_j\land b_i)\lor b_j\bigr)
    \\
    \val
    &\bigl(a_k\land a_j\land a_i,\
       (a_k\land a_j\land b_i)\lor(a_k\land b_j)\lor b_k\bigr).
  \end{align*}
  The two expressions are equivalent. 

Second, we prove that $(1,0)$ is the identity element of $\ecop$.
For $(a, b), (x,y)\in \booleanpairs$, we solve for $(x,y)$ equalities $(a,b)\ecop (x,y)\val (a,b)$ and $(x,y)\ecop (a,b)\val (a, b)$  as follows:
\begin{align*}
\phantom{{}\implies{}} &
(a, b)\ecop (x, y)\val (a,b)
\\
\implies &
(a\wedge x, (a\wedge y)\vee b) \val (a, b)
\\
\implies &
a\wedge x \val a \text{ and }  (a\wedge y)\vee b \val b
\\
\implies &
x \val 1 \text{ and } (a\wedge y)\val 0
\\
\implies &
x \val 1 \text{ and } y\val 0
\end{align*}
\begin{align*}
\phantom{{}\implies{}} &
(x, y)\ecop (a, b)\val (a,b) 
\\
\implies &
(x\wedge a, (x\wedge b)\vee y)\val (a,b)
\\
\implies &
x\wedge a \val a \text{ and }  (x\wedge b)\vee y \val b
\\
\implies &
x \val 1 \text{ and }  b\vee y \val b
\\
\implies &
x \val 1 \text{ and }  y \val 0
\end{align*}
Therefore, the identity element of $\ecop$ is $(1, 0)$.
\end{proof}

\ecopcorrectness*

\begin{proof}
Since rules \eqref{eq:holdsAt1_discrete_inertia}--\eqref{eq:holdsAt2_discrete_inertia} are the only ones defining $\holdsAt$, their sequential evaluation yields expression \eqref{eq:ec_recurrence}, which is equivalent to $\holdsarray[T]\val \boolrect{T}(\holdsarray[T\minus 1])$ based on expression \eqref{eq:affine_boolean}.
By induction on $T$, we have $\holdsarray[T] \val (\boolrect{T} \circ \dots \circ \boolrect{1})(\holdsarray[0])$, which is equivalent to $\boolrect{(\astar_T,\bstar_T)}(\holdsarray[0])$, based on Proposition \ref{prop:composition}.
Since $(\booleanpairs, \ecop, (1,0))$ is a monoid (Proposition \ref{prop:ec_monoid}), Proposition \ref{prop:allprefixsums} guarantees that parallel-scan correctly computes the all-prefix-sums array with $\ecop$ over pairs $(a_T,b_T)$, i.e., pairs $(\astar_T,\bstar_T)$ for all $T\in\window$. 
Thus, computing $\holdsarray[T]$ by applying $\boolrect{(\astar_T,\bstar_T)}$ to $\holdsarray[0]$ yields the same results as the sequential evaluation of rules \eqref{eq:holdsAt1_discrete_inertia}--\eqref{eq:holdsAt2_discrete_inertia} for every $T\in\window$.
\end{proof}

\tensorcorrectness*
\begin{proof}
The arithmetic operations used in Tensor-EC correspond one-to-one to Boolean operations, i.e., multiplication realises $\wedge$, $1\minus\termarray$ realises $\neg\termarray$ and thresholded addition ($x\plus y\mapsto 1$ if $x\plus y>0$) realises $\vee$.
Thus, the per-slice tensor recurrence computed by Tensor-EC is equivalent to recurrence \eqref{eq:ec_recurrence} applied independently to each of the $m^2$ constant pairs.
By Theorem~\ref{thm:ecop_correctness}, parallel-scan reproduces this recurrence for each such pair; hence it yields the same $\holdselem{X}{Y}{T}$ as Tensor-EC for every grounding.
\end{proof}

\probcompositionequivalence*
\begin{proof}
  We have:
  \begin{align*}
    (\probrect{(a_j,b_j)}\circ \probrect{(a_i,b_i)})(x) &\val \probrect{(a_j,b_j)}\bigl(\probrect{(a_i,b_i)}(x)\bigr) \\
    &\val (a_j\probrect{(a_i,b_i)}(x)) \plus b_j  \\
    &\val (a_j(a_ix\plus b_i)) \plus b_j  \\
              &\val (a_ja_i x \plus a_j b_i) \plus b_j  \\
              &\val ((a_ja_i) x) \plus (a_jb_i\plus b_j)\\
              &\val  \probrect{(a_ja_i, a_jb_i\plus b_j)}(x) \\
              &\val  \probrect{(a_j,b_j)\pecop (a_i,b_i)}(x) \qedhere
  \end{align*}
\end{proof}

\pecmonoid*
\begin{proof}
First, we prove that $\pecop$ is associative.

  Let $(a_i,b_i), (a_j,b_j), (a_k,b_k)\in\reals^2$. We have:
  \begin{align*}
    \phantom{{}\val{}} &
    \bigl((a_k,b_k)\pecop(a_j,b_j)\bigr)\pecop(a_i,b_i)
    \\
    \val &
    \bigl(a_ka_j,\ a_kb_j\plus b_k\bigr)\pecop(a_i,b_i)
    \\
    \val &
    \bigl(a_ka_ja_i,\ a_ka_jb_i\plus a_kb_j\plus b_k\bigr)
  \end{align*}
  Moreover, we have:
  \begin{align*}
    \phantom{{}\val{}} &
    (a_k,b_k)\pecop\bigl((a_j,b_j)\pecop(a_i,b_i)\bigr)
    \\
    \val  &
    (a_k,b_k)\pecop\bigl(a_ja_i,\ a_jb_i\plus b_j\bigr)
    \\
    \val  &
    \bigl(a_ka_ja_i,\ a_ka_jb_i\plus a_kb_j\plus b_k\bigr).
  \end{align*}
  The two expressions are equivalent. 

Second, we prove that $(1,0)$ is the identity element of $\pecop$.
For $(a, b), (x,y)\in \realpairs$, we solve for $(x,y)$ equalities $(a,b)\pecop (x,y)\val (a,b)$ and $(x,y)\pecop (a,b)\val (a, b)$  as follows:
\begin{align*}
\phantom{{}\implies{}} &
(a, b)\pecop (x, y)\val (a,b)
\\
\implies &
(ax, ay\plus b) \val (a, b)
\\
\implies &
ax \val a \text{ and }  ay\plus b \val b
\\
\implies &
x \val 1 \text{ and } ay\val 0
\\
\implies &
x \val 1 \text{ and } y\val 0
\end{align*}
\begin{align*}
\phantom{{}\implies{}} &
(x, y)\pecop (a, b)\val (a,b)
\\
\implies &
(xa, xb\plus y)\val (a,b)
\\
\implies &
xa \val a \text{ and }  xb\plus y \val b
\\
\implies &
x \val 1 \text{ and }  b\plus y \val b
\\
\implies &
x \val 1 \text{ and }  y \val 0
\end{align*}
Therefore, the identity element of $\pecop$ is $(1, 0)$.
\end{proof}

\pecopcorrectness*

\begin{proof}
Prob-EC computes $\pholdsarray[T]$ following the inertia axiom in rules~\eqref{eq:holdsAt1_discrete_inertia}--\eqref{eq:holdsAt2_discrete_inertia}; under the independence assumption of Section~\ref{sec:probec}, this evaluation is given by recurrence~\eqref{eq:h_prob_simple}, i.e., $\pholdsarray[T]\val\probrect{T}(\pholdsarray[T\minus 1])$ based on expression~\eqref{eq:affine_prob}.
The remainder is identical to the proof of Theorem~\ref{thm:ecop_correctness},
substituting $\realpairs$ for $\booleanpairs$, $\pecop$ for $\ecop$, and
Propositions~\ref{prop:prob_composition} and~\ref{prop:pec_monoid} for
Propositions~\ref{prop:composition} and~\ref{prop:ec_monoid}.
\end{proof}

\probtensorcorrectness*
\begin{proof}
Tensor-pEC inertia evaluation is equivalent to $m^2$ independent Prob-EC inertia evaluation (recurrence \eqref{eq:h_prob_simple}), one for each grounding of the FVP~\cite{tsilionis2025tensor}. By Theorem \ref{thm:pecop_correctness}, each recurrence \eqref{eq:h_prob_simple} is evaluated correctly via parallel-scan, and thus our approach yields the same results as Tensor-pEC.
\end{proof}

\end{document}